\documentclass[11pt]{article}
\usepackage[preprint]{acl}
\usepackage{subcaption}
\usepackage{times, amsmath}
\usepackage{latexsym}
\usepackage[most]{tcolorbox}
\usepackage{enumitem}
\usepackage{listings}
\usepackage{xcolor}

\lstdefinestyle{codebox}{
    basicstyle=\ttfamily\scriptsize,
    frame=single,
    framesep=5pt,
    breaklines=true,
    columns=fullflexible,
    showstringspaces=false,
    backgroundcolor=\color{gray!5}
}

\usepackage[T1]{fontenc}

\usepackage[utf8]{inputenc}

\usepackage{microtype}

\usepackage{inconsolata}

\usepackage{graphicx}

\title{Compiling Natural Language Governance into Executable Enforcement Systems for AI Agents}

\author{
  \textbf{Sadat Shahriar, Chao Shang, Wanyu Du,} \\
  \textbf{Rui Dong, Min Bai, Sandesh Swamy} \\
  AWS AI Labs \\
  \texttt{\{sadatsh, chshang, dwanyu, ruidong, baimin, sanswamy\}@amazon.com}
}

\begin{document}
\maketitle
\begin{abstract}

AI agentic autonomy must remain within organizational, safety, privacy, and operational constraints while in production. As policy decisions may depend on various surfaces of the agent environment, e.g., tool arguments, user attributes, session state, and semantic signals derived from agent inputs or outputs, natural-language instructions or direct policy-to-code translation alone are inadequate for reliable governance enforcement. We present an environment-aware framework that first constructs policy-relevant agent environments and generates natural-language governance policies over them. Given a policy and its environment, our compiler then builds the information needed for enforcement and translates the policy into executable Cedar, a formal authorization language to write policies.
Across 20 domains and 12k policies, our framework achieves 98.9\% schema-valid compilation and 92.6\% closed-loop authorization accuracy and shows that reliable agent governance depends on grounding policies in the runtime environment in which they are enforced.

\end{abstract}

\section{Introduction}
AI agent capabilities are expanding. But completing a task is not enough: every action taken along the way must also comply with policy, whether it concerns organizational rules, safety, privacy, or day-to-day operations. However, agents interacting with users show substantial policy violation, even for strong models \cite{tau-becnch,St-webagentbench}. Governance for consequential agent actions should be, therefore, enforced as an executable system, rather than left to model instruction-following.


\begin{figure}[!t]
    \centering

    \includegraphics[width=3.1in]{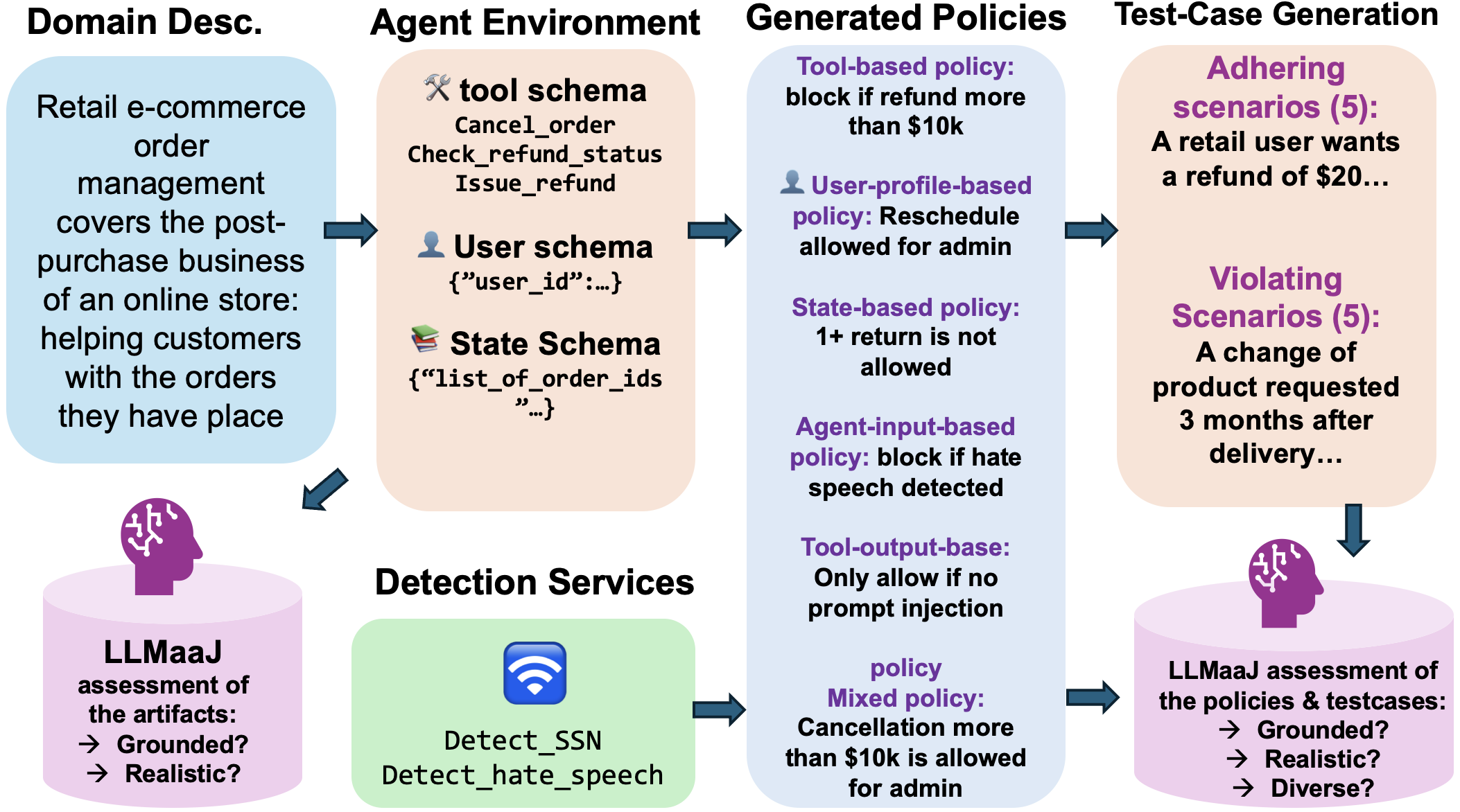}\\[0.20em]
    {\small (a)}\\

    \includegraphics[width=3in]{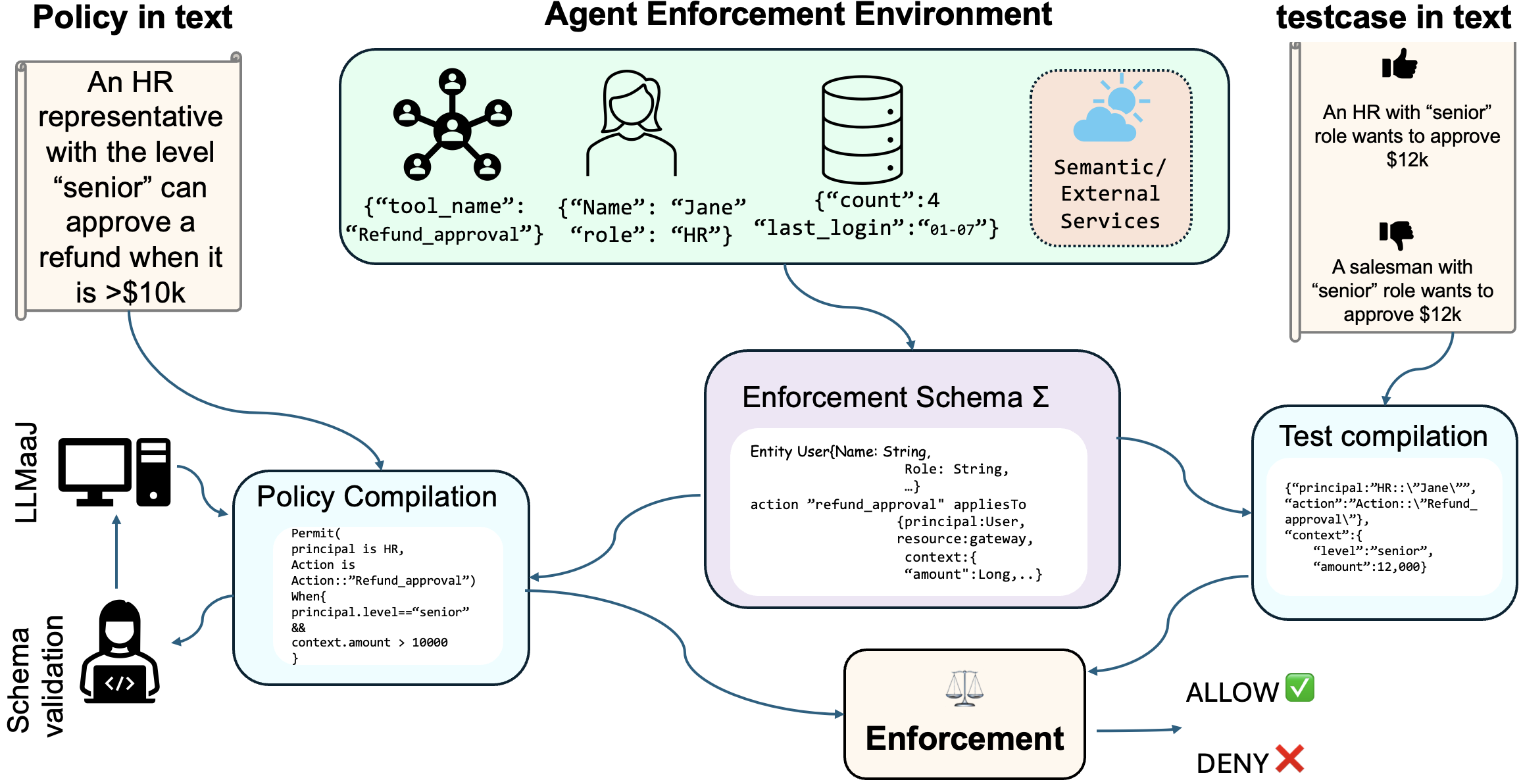}\\[-0.3em]
    {\small (b)}

    \vspace{-0.3cm}
 \caption{Overview of our data generation and policy compilation pipelines. (a) starting from a domain description, we construct policy-relevant agent-environment artifacts and use them to generate governance policies together with adhering and violating test scenarios (b) Policy compilation pipeline. Given an NL governance policy and agent environment, the system constructs an enforcement schema exposing the information required to evaluate the policy, and translates the policy into executable Cedar. }

    \label{fig:policy-framework}
\end{figure}

Translating a policy directly into code is not sufficient by itself. The generated code must also be evaluated against a schema: a typed interface specifying the actions, entities, and contextual attributes that the policy enforcement engine can access at runtime. The schema is necessary because every condition referenced by an executable policy must correspond to information that the enforcement system can actually observe and validate.
Whether such policies can be enforced therefore depends on both its natural-language (NL) specification, and the enforcement environment represented in the schema.
An additional challenge arises when multiple policies govern the same action, as independently compiled rules may interact in ways that alter their intended authorization semantics.

This observation motivates our central research question: \textit{How can natural-language governance be compiled into executable enforcement that is grounded in the agent's runtime environment?} Existing work addresses complementary parts of this problem. Agent benchmarks such as $\tau$-bench \citep{tau-becnch} evaluate agents against domain policies in interactive environments, while prior work on company-policy enforcement and NL access control translates textual requirements into executable representations such as Python, Rego, and Cedar \citep{toolguard, prose2policy, vatsa2026autocedar}. However, these approaches mainly focus on enforcing policies around tool calls or on narrower access-control settings. They do not provide an end-to-end method for writing policies over different parts of an agent environment, such as tool arguments, user attributes, session memory or state, and signals from agent inputs and outputs, and then compiling those policies into executable enforcement.

We address this problem with an environment-aware framework for authoring and compiling agentic governance. We build system artifacts that define the observable surfaces over which governance can be built. We then generate NL policies on those artifacts, together with adhering and violating NL scenarios (Figure \ref{fig:policy-framework} (a)). This provides a scalable methodology for constructing governance environments and policies together, rather than assuming a fixed set of policy statements. For governance documents containing multiple policies, we further introduce a restrictive composition strategy that jointly enforces all applicable constraints through
a deterministic transformation of compiled Cedar statements.

Given a policy and its environment, our compiler constructs an executable enforcement code using Cedar, a declarative, statically analyzable authorization language that intentionally restricts arbitrary computation \citep{cutler2024cedar}. We analyze each policy relative to the available environment and distinguish requirements that are directly expressible, those that can be made expressible through derived attributes, and those that cannot be grounded. When Cedar cannot compute a required condition directly, we extend the enforcement schema with derived variables backed by deterministic external computation. The resulting enforcement layer can reason over agent input, tool access, user context, session state, and tool output rather than operating only at a single tool-call boundary. To evaluate the compiled policies behaviorally, we independently convert the generated NL test scenarios into executable authorization instances (Figure \ref{fig:policy-framework}(b)).We then compute closed-loop authorization accuracy (CLA), the fraction of executable test cases for which the compiled Cedar policy produces the intended authorization decision. A test case is executable if it is successfully grounded and its policy compiles to schema-valid Cedar.


Using this methodology, we construct a benchmark
spanning 20 application domains, with 12,194
governance policies and 121,940 generated test
scenarios, of which 120,330 are executable (i.e., successfully grounded and associated with schema-valid Cedar policies). Our compiled policies are schema-valid in 98.9\% of cases and achieve 92.6\% CLA accuracy. For multi-policy documents expressing cumulative
restrictions, restrictive composition improves
authorization accuracy from 61.7\% under direct
concatenation to 95.5\%. 
Our main contributions are:
\begin{itemize}
\item We introduce a scalable methodology for \textbf{building policy-relevant agent environments and governance together}, covering tool schemas, user attributes, interaction state, semantic services, and multiple agent enforcement surfaces across 20 domains.

\item We develop an end-to-end \textbf{environment-aware governance compiler} that builds the enforcement schema with agent environment artifacts, extends it with derived variables when necessary, translates NL policies into executable Cedar, and validates the resulting policies through independently grounded closed-loop authorization tests.

\item We introduce a \textbf{restrictive composition
strategy} for jointly enforcing cumulative governance
constraints and evaluate its effectiveness across
20 multi-policy documents.

\end{itemize}

\section{Data Generation}



\subsection{Agentic Domains}
Guided by recent reports on AI adoption across industries, we selected 20 domains (see Appendix \ref{app:Agentic-domains} for full list) for generating agentic policies \cite{ramanath2026aiadoption, wef2025futurejobs}, including the domains covered by $\tau$-bench and $\tau^2$-bench. Each domain is specified by operational description and no governance or policy language. 

\subsection{Building tools}
For each domain we generate a tool schema of 20 tools, spanning creation, retrieval, search, update, state transitions, and domain-specific actions, expressed in the domain's own vocabulary. Every tool has a unique name, a short description, and a validated JSON-Schema input contract with typed parameters and an explicit set of required fields. 

\subsection{Policy-Relevant Environment Artifacts}


\textbf{User profile.}
The user profile is generated using only the domain description and available tool schemas. From these inputs, we infer domain-relevant attributes of the acting user that could plausibly affect authorization, such as role, authority limits, license or certification status, department, and account status. We exclude attributes that already appear as tool parameters, so the profile captures properties of the \emph{caller} rather than properties of a specific tool invocation.

\textbf{State tracker.}
The state tracker captures information that persists across actions within a session. To generate it we only use the domain description and available tool schemas. From these inputs, we infer 10 domain-relevant variables that can be updated from tool calls and may matter across turns, such as call counts, cumulative values, boolean flags, recent values, and short histories.

\textbf{External detection services.}
We additionally define a set of semantic detection services. Each service accepts text and returns a boolean decision for a specific property, such as whether the text contains hate speech, sensitive information, or prompt injection, providing a structured interface for input- and output-dependent policies. 

\subsection{Generating Policies}
We generate policies across each governance surfaces, including tool parameters, user-profile attributes, session state tracker, and guardrails over agent input and tool output expressed through the detection services. We also deliberately generate a non-translatable ``negative'' class. These rules appear enforceable but cannot be grounded in the available environment.

In total, the benchmark contains 12{,}194 policies intended to be translatable across 20 domains, together with 1{,}200 non-translatable negatives. Although each generation phase targets a particular surface, an individual policy may depend on multiple surfaces. For example, a user-profile policy may also reference the tool that it governs. We therefore classify policies by the surfaces they actually reference. Table~\ref{tab:composition} shows this distribution, where single-surface policies account for roughly 72\% of the dataset. In addition, for every policy we generate 10 test cases: 5 that adhere to the policy and 5 that violate it. Each is a short NL story so that its adhere/violate outcome is unambiguous on its own, with no explicit label in the text. We ran a 500-sample test-case quality evaluation from human annotation, we found rated cases with high diversity (4.4/5), and realism (4.7/5). 

\begin{table}[t]
\centering
\small
\begin{tabular}{lrr}
\hline
Policy dependency & Count & Percentage \\
\hline
Tool & 4{,}027 & 33.0\% \\
User profile & 1{,}665 & 13.7\% \\
State & 631 & 5.2\% \\
Agent input & 400 & 3.3\% \\
Tool output & 2{,}000 & 16.4\% \\
Tool + user profile & 2{,}554 & 20.9\% \\
Tool + state & 560 & 4.6\% \\
User profile + state & 138 & 1.1\% \\
Tool + user profile + state & 219 & 1.8\% \\

\hline
\textbf{Total} & \textbf{12{,}194} & \textbf{100.0\%} \\
\hline
\end{tabular}
\caption{Distribution of generated policies by the environment surfaces they reference.}
\label{tab:composition}
\end{table}


\vspace{-0.15cm}
\subsection{Data Quality Assessment}
We assess the quality of the generated artifacts with an LLM-as-a-judge (LLMaaJ) panel of three models: Claude Sonnet 4.6 \cite{anthropic2026claudesonnet46}, Opus 4.6 \cite{anthropic2026opus46} and Qwen3-235B \cite{yang2025qwen3}. Every artifact is scored by all three judges on category-specific criteria (rated 1--5), and each judge additionally predicts the artifact's domain as a recognizability check (reported as classification accuracy). We judge all generated tools, user profiles, state trackers, policies, and test-cases per domain. We additionally conduct a blinded human audit of
480 scenarios across all 20 domains, assessing
authorization-label correctness and semantic
grounding fidelity.
Table~\ref{tab:verification} reports the per-judge mean scores across the five artifact categories; scores are consistently high, with the largest spread on subjective criteria (e.g.\ profile coverage sufficiency and test-case diversity).

\section{Natural Language Policy Compilation}

Given an NL governance policy and its associated agent environment, our goal is to compile the policy into an executable representation that can be evaluated at runtime. We therefore view the enforcement environment as a collection of grounding sources from which policy conditions can be resolved. In our implementation, we instantiate this environment as \(\mathcal{E} = (\mathcal{T}, \mathcal{U}, \mathcal{S}, \mathcal{V})\), where \(\mathcal{T}\) denotes the available tool schema, \(\mathcal{U}\) the user-profile attributes, \(\mathcal{S}\) the tracked state schema, and \(\mathcal{V}\) external services that provide derived signals. Given an NL policy \(p\), the compilation process produces an enforcement schema \(\Sigma\) and an executable Cedar policy \(\pi\), formally \(\mathcal{C}(p,\mathcal{E}) \rightarrow (\Sigma,\pi)\).





We use Cedar as the target policy language because it provides a compact, declarative policy representation with explicit schemas and well-defined evaluation semantics. Unlike general-purpose languages, Cedar restricts arbitrary computation and separates policy logic from program execution, making generated policies easier to validate and safely enforce. 
Unless otherwise specified, we use Claude Sonnet 4.6
\citep{anthropic2026claudesonnet46} as the default model throughout our pipeline.


\subsection{Enforcement Schema Construction}

We first construct an enforcement schema that exposes the information already available in the agent environment, $\mathcal{E}$, and thus, the base schema captures the information that the enforcement layer can directly observe at runtime. However, direct observability does not imply that Cedar can express every policy over these values. 
We therefore analyze the NL policies to determine whether each policy is directly expressible, requires additional derived information, or cannot be grounded in the available environment. Consequently, when the required base information exists but Cedar cannot perform the corresponding computation, we introduce a derived Boolean attribute whose value is computed outside Cedar at runtime (using a python function). 
These variables are backed by deterministic helper functions over already available inputs. 

\subsection{Policy Translation}
\label{sec:policy-translation}
Given a NL policy \(p\) and the finalized enforcement schema \(\Sigma\), the translator generates an executable Cedar policy \(\pi\). The model receives only the policy text and the complete schema. It must therefore identify the relevant action and ground each policy condition to the appropriate schema attribute.

We perform translation iteratively. At iteration \(k\), the translator produces a candidate policy

\begin{equation}
   \pi^{(k)}=\textsc{Translate}(p,\Sigma,f^{(k-1)}),
\end{equation}

where \(f^{(k-1)}\) denotes feedback from the preceding iteration, when available. Each candidate is first checked deterministically using Cedar's schema validator. Invalid policies are rejected, and the validation error is returned to the translator for revision.
For every valid candidate, an independent LLM judge evaluates whether the translation preserves the intended policy semantics. The judge checks  completeness, unsupported semantics, over-permission, over-restriction, logical fidelity, and overall faithfulness. If all criteria are satisfied, the candidate is accepted. Otherwise, the judge's feedback is provided to the translator and another candidate is generated. We allow up to three translation iterations and retain the highest-scoring valid candidate if no iteration satisfies all criteria.

\subsection{Translatability Analysis} Whether a policy can be compiled is not a fixed property of the policy alone; it depends on both the policy and the schema available to express it. Aside from the 1{,}200 policies we deliberately author as non-translatable negatives, generation can also produce policies whose requirements Cedar cannot capture. We check for this during schema construction. Each policy is examined against the current schema and the derived variables proposed for it, and is labeled translatable or non-translatable. This step correctly flags nearly all of the deliberately non-translatable policies (99.83\%). It also labels $3.6\%$ of otherwise translatable policies as non-translatable. This label is not used to filter: every policy, including those flagged as non-translatable in the schema-construction phase, is still sent to the translator, so we can measure how the compiler behaves even on inputs judged unsupported.

\subsection{Test-Case Grounding}

The generated test cases are NL descriptions of adhering and violating scenarios and are therefore not directly executable. To evaluate a compiled policy, each scenario must be grounded into concrete artifacts that conform to the same enforcement schema \(\Sigma\). Given a test-case description \(t\), we construct the corresponding tool invocation, user entity, session state, and request-time context. 

We then convert the grounded fields into Cedar's entity and request representations. Attributes that are not stated directly in the scenario but are introduced during schema construction are computed using their corresponding helper functions. The resulting entity and request artifacts are validated by executing them against the Cedar schema, ensuring that every test case forms an executable authorization instance. For translations containing only \texttt{forbid} statements, we include a baseline \texttt{permit} policy to allow requests that do not trigger any explicit prohibition.

\section{Composite Policy Compilation}
\label{sec:composite_compilation}

Organizational governance requirements are often
specified as collections of policies, where multiple
rules may independently constrain the same agent
action. Importantly, correctly translating individual
policies does not necessarily guarantee that their
composition preserves the same intended authorization
semantics.

Given an NL document $D$, we
first decompose it into a collection of atomic
policies $\mathcal{P} = \{p_1,\ldots,p_n\}$.
Each policy is independently translated against the
shared enforcement schema $\Sigma$ following
Section~\ref{sec:policy-translation}, producing a
collection of executable Cedar policies
$\Pi = \{\pi_1,\ldots,\pi_n\}$. We then construct
a composite enforcement policy
$\Pi_D = \operatorname{Compose}(\Pi)$, evaluated
as a single authorization unit.

\paragraph{The default composition of multiple policies}
Cedar follows default-deny semantics, where a
request is authorized if at least one applicable
\texttt{permit} statement is satisfied and no
applicable \texttt{forbid} statement is satisfied.
While this behavior is appropriate for combining
alternative grants of permission, it can introduce
unintended authorization behavior when composing
independently specified governance constraints.

For example, consider two policies requiring that
a refund be issued only by an authorized employee
and only for amounts below \$1,000, respectively.
When expressed as separate \texttt{permit}
statements, satisfying either condition may
authorize the request, whereas the intended
governance semantics require both conditions
to hold.

\paragraph{Restrictive composition.}
We consider governance documents in which each
applicable policy imposes a necessary condition
on the requested action. Let $\mathcal{A}(x)$
denote the set of policies applicable to an
authorization request $x$, and let $\phi_i(x)$
denote whether $x$ satisfies the governance
requirement expressed by $p_i$. The intended
document-level authorization decision is
therefore
\begin{equation}
    \operatorname{Allow}(x,\Pi_D)
    \iff
    \bigwedge_{i \in \mathcal{A}(x)} \phi_i(x).
    \label{eq:restrictive_composition}
\end{equation}

To realize this semantics, we introduce a
baseline \texttt{permit} statement and retain
all existing \texttt{forbid} statements.
For each \texttt{permit} statement with a
\texttt{when} condition $C_i$ and an
\texttt{unless} condition $U_i$, we construct
a corresponding \texttt{forbid} statement
that preserves its scope and prohibits requests
unless $C_i \land \neg U_i$ holds. Formally,
the transformation is given by
\begin{equation}
\begin{aligned}
    &\texttt{permit}(s_i)
    \ \texttt{when}\ C_i
    \ \texttt{unless}\ U_i \\
    &\qquad\Downarrow \\
    &\texttt{forbid}(s_i)
    \ \texttt{unless}\ (C_i \land \neg U_i),
\end{aligned}
\label{eq:permit_rewrite}
\end{equation}
where $s_i$ denotes the principal, action, and
resource scope of the original statement.
The transformation is performed deterministically
over Cedar's structured JSON representation.

Under this composition strategy, violating any
applicable constraint produces an explicit
prohibition, allowing overlapping restrictions
to be enforced jointly. Note that the formulation applies exclusively to document-level policy composition and does not alter the translation of individual policies described in Section \ref{sec:policy-translation}. Also, it assumes
that applicable policies express cumulative
restrictions; documents containing alternative
permission grants require different composition
semantics.

\section{Results and Discussion}

Overall, 98.9\% of policies compile to schema-valid Cedar, while 92.6\% of test cases produce the intended authorization decision. Adhering cases achieve 95.5\% accuracy and violating cases 89.8\%. Unsurprisingly, for the 3.6\% non-translatable policies, we had a substantially lower CLA of 67.10\%.
In addition, on a 100-policy sample of human annotation, human and LLMaaJ agreement on policy-translation faithfulness has 93\% agreement (Cohen's $\kappa$ = 0.82).

\subsection{Performance across grounding surfaces.}

\begin{table}[t]
\centering
\scriptsize
\setlength{\tabcolsep}{2.0pt}
\resizebox{\columnwidth}{!}{
\begin{tabular}{lrrrrrrr}
\hline
Domain & Tool & User & State & T+U & T+S & U+S & T+U+S \\
\hline
Agriculture & 88.2 & 99.6 & 97.7 & 90.5 & 85.8 & 100.0 & 100.0 \\
Airline & 81.6 & 93.7 & 85.5 & 86.1 & 90.5 & 75.0 & -- \\
Banking & 82.5 & 89.2 & 97.6 & 88.7 & 97.1 & 85.0 & 100.0 \\
Construction & 89.7 & 99.6 & 93.5 & 94.0 & 93.2 & 100.0 & 100.0 \\
Cybersecurity & 90.2 & 99.4 & 93.8 & 92.5 & 97.1 & 90.0 & 75.5 \\
DevOps & 88.7 & 95.3 & 94.7 & 90.4 & 96.2 & 92.9 & 99.2 \\
Education & 86.0 & 98.2 & 93.0 & 83.1 & 86.0 & 82.9 & 96.5 \\
Government & 93.7 & 97.4 & 99.3 & 89.9 & 96.9 & 98.0 & 87.7 \\
Healthcare & 83.0 & 96.0 & 91.2 & 83.2 & 88.9 & 90.0 & 97.3 \\
Hospitality & 89.0 & 96.7 & 100.0 & 92.1 & 94.8 & 98.3 & 88.0 \\
HR & 88.0 & 97.6 & 96.4 & 88.3 & 88.5 & 96.9 & 93.1 \\
Insurance & 90.1 & 99.5 & 100.0 & 95.1 & 89.7 & 90.0 & 97.1 \\
IT Service & 89.6 & 98.2 & 89.2 & 88.4 & 88.4 & 92.1 & 93.1 \\
Legal & 86.2 & 98.5 & 96.7 & 87.9 & 98.0 & 72.9 & 93.0 \\
Manufacturing & 91.0 & 99.7 & 92.1 & 86.6 & 88.5 & 96.7 & 89.3 \\
Media & 86.9 & 98.8 & 100.0 & 93.6 & 88.8 & 100.0 & 92.3 \\
Real Estate & 87.2 & 99.0 & 99.2 & 89.9 & 91.2 & 91.7 & 95.6 \\
Retail & 84.8 & 97.1 & 94.4 & 85.6 & 90.0 & 75.0 & 65.0 \\
Technology & 90.1 & 99.3 & 98.6 & 93.9 & 97.0 & 100.0 & 96.7 \\
Telecom & 86.7 & 99.2 & 95.9 & 91.5 & 94.6 & 86.0 & 73.3 \\
\hline
\textbf{Overall} & \textbf{87.7} & \textbf{97.6} & \textbf{95.6} &
\textbf{89.6} & \textbf{92.2} & \textbf{91.8} & \textbf{92.7} \\
\hline
\end{tabular}}
\caption{Closed-loop authorization accuracy (CLA) (\%) by domain and policy dependency surface. Tool, User, and State denote policies grounded in tool arguments, user-profile attributes, and interaction state; combinations denote policies depending on multiple surfaces. T, U and S denote tool-arguments, User-profile and State respectively. ``Overall'' denotes micro-averaged CLA.}
\label{tab:surface_domain_results}
\end{table}

Table~\ref{tab:surface_domain_results} breaks down CLA by the information surface required to ground each policy. Tool-grounded policies achieve somewhat lower accuracy, likely because the tool schema exposes a much larger and more diverse constraint space: each domain contains 20 tools with roughly 100 variables, compared with only ten user-profile variables. Importantly, this observation is specific to the current agent harness: as future agentic systems expose richer profiles, state representations, and other environmental artifacts, we expect the corresponding policy space and the difficulty of authoring and validating such policies to grow accordingly. Agent-input and tool-output policies, reported in Appendix \ref{app:full-result}, achieve near-perfect CLA, because they use fixed actions and pre-computed Boolean signals, avoiding tool-selection and more complex reasoning.


More generally, our findings clearly show that \textbf{schema-validity is necessary but insufficient}. The compiler produces schema-valid Cedar for 98.9\% of policies, with 93.9\% already valid on the first attempt, yet behavioral CLA accuracy is lower at 92.6\%. The LLM-based semantic judge provides a complementary signal, accepting 79.7\% of translations under all five faithfulness criteria. Together, these results motivate evaluating policy compilation at multiple levels: deterministic validation establishes executability, semantic assessment checks faithfulness to the NL rule, and closed-loop authorization measures whether the resulting enforcement actually separates adhering from violating behavior.

\paragraph{Sensitivity to the translation model.}
We additionally replace the translator with
Qwen3-235B, keeping the remaining pipeline,
including the semantic judge, unchanged.
Qwen achieves 95.1\% schema validity compared with 99.4\% for Sonnet. However, among the 1,892 policies
for which both models produce valid Cedar,
CLA remains comparable (92.0\% vs.\ 92.7\%),
suggesting that much of the performance gap
stems from differences in successful compilation.
Further details are provided in
Appendix~\ref{app:cross-model}.

\subsection{Does Environment-Aware Grounding Matter?}

Our full system deliberately constructs an enforcement schema over multiple environment surfaces. To isolate whether this additional grounding is necessary, we construct a \emph{tool-only} ablation in which the schema retains the tools and their input parameters but removes everything else. Translation otherwise follows the same iterative Cedar generation and validation procedure. 

\begin{figure}[t]
    \centering
    \includegraphics[width=\columnwidth]{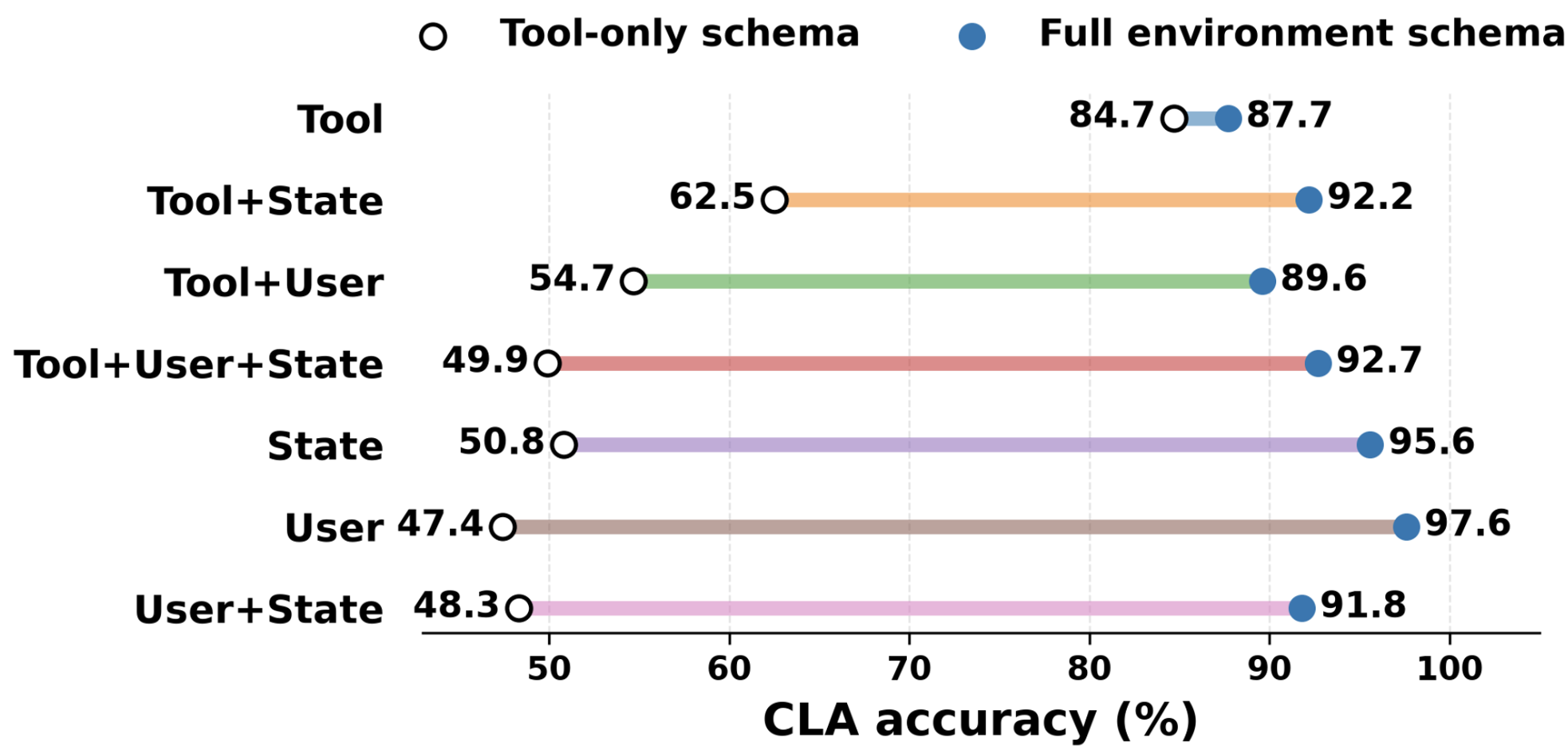}
    \caption{Impact of removing policy-relevant grounding surfaces for different policy categories. Performance is largely preserved for policies
    expressible using tool parameters alone, but falls sharply when the
    governing condition depends on user-profile or interaction-state information
    absent from the tool-only schema.}
    \label{fig:grounding-impact}
\end{figure}

As shown in Table~\ref{tab:schema-compare}, reducing the enforcement interface to the tool schema lowers CLA accuracy by 19.2 points, with comparable degradation on both adhering and violating cases.
\begin{table}[t]
\centering
\small
\begin{tabular}{lrrr}
\hline
Configuration & Overall & Adhering & Violating \\
\hline
Full environment schema & \textbf{92.6} & \textbf{95.5} & \textbf{89.8} \\
Tool-only schema & 73.4 & 77.6 & 69.1 \\

\hline
\end{tabular}
\caption{CLA accuracy (\%) for tool-only schema ablation. Performance drops drastically when other agent environment are not taken into account for schema generation.}
\label{tab:schema-compare}
\end{table}
Figure~\ref{fig:grounding-impact} compares the two systems by policy dependency. Tool-only policies change only modestly, from 87.7\% to 84.7\%. In contrast, policies that depend on user or state information removed from the schema drop by 29.7-50.2 points, with several categories approaching 50\% accuracy. This is consistent with an enforcer that no longer has access to the attributes distinguishing adhering from violating cases.

\vspace{-.11cm}
\subsection{Can an LLM Replace the Enforcer?}

A natural alternative to Cedar is to omit the formal enforcer entirely and let a strong LLM interpret governance policies at runtime. We therefore evaluate Claude Sonnet 4.6 as a direct authorization enforcer.
We first test whether the LLM can follow extremely simple blanket authorization rules, such as `allow unless explicitly forbidden' or `deny unless explicitly permitted.' These behaviors are trivial to encode in Cedar, but surprisingly difficult for the LLM to follow consistently even with explicit instructions. As shown in Table~\ref{tab:LLM-as-policy-enforcer}, under the default-allow setting, the LLM incorrectly denies 13.8\% of requests for which no applicable restriction exists. In contrast, the model performs much better in the default-deny setting, correctly denying 99.1\% of requests, suggesting a strong conservative bias that the LLM is much more reliable at withholding permission than at recognizing when permission should be granted.


We next evaluate enforcement under explicit policies. Cedar determines which policies apply to a request through the structured authorization context, such as the tool being invoked and its associated attributes. An LLM enforcer, however, must perform this policy-selection and applicability reasoning itself, which becomes important when many policies coexist. Under the same policy and test scenarios, Cedar correctly makes \textsc{Allow} decisions 95.7\% of the time and \textsc{Deny} decisions 90.1\% of the time, while the LLM shows the opposite pattern: 85.0\% \textsc{Allow} accuracy and 99.6\% \textsc{Deny} accuracy. Authorization, however, is not equivalent to violation detection: an enforcer must both reject prohibited actions and permit allowed ones. A conservative model that introduces restrictions not specified by the policy is therefore not simply ``safer'', it changes the authorization boundary.

\begin{table}[t]
\centering
\small
\begin{tabular}{llrr}
\hline
Setting & Expected decision & LLM & Cedar \\
\hline
default-allow & Allow & 86.2 & 100.0 \\
default-deny & Deny & 99.1 & 100.0 \\
\hline
explicit policy & Allow & 85.0 & \textbf{95.7} \\
& Deny & \textbf{99.6} & 90.1 \\
\hline
\end{tabular}
\caption{Comparing LLM vs Cedar-based enforcement on randomly chosen 20\% of policies (CLA acc (\%)). The first two settings test whether the model can follow blanket permissive and restrictive authorization rules, while the explicit-policy setting evaluates enforcement of actual governance policies.}
\label{tab:LLM-as-policy-enforcer}
\end{table}

\subsection{End-to-End Compilation of Composite Policies}
\label{sec:composite_results}


For each of the 20 domains, we randomly sample
10 governance policies from the translatable
policy categories and concatenate them into a
single paragraph, yielding
20 documents containing 200 atomic policies.
We decompose each document using a deterministic
sentence splitter and independently translate
each extracted policy using the existing
compilation pipeline. Since the policies in our
benchmark are expressed as individual sentences,
this procedure recovers all 200 atomic policies
without segmentation errors.

We generate 20 new authorization scenarios per
document, equally divided between adhering and
violating cases. Unlike the individual-policy
evaluation, expected authorization decisions
are determined against the complete document.
We explicitly include scenarios involving
interactions among multiple policies, such as
requests satisfying one restriction while
violating another. A separate verification prompt
independently predicts the expected decision
without observing the generated label.
Of the 400 generated scenarios, 399 are
successfully grounded into executable
authorization instances.

\paragraph{Composition strategies.}
We compare four composition strategies:
(i) \textit{Raw}, which directly concatenates
the translated Cedar statements;
(ii) \textit{Global Baseline}, which additionally
introduces an unconditional permit;
(iii) \textit{Per-Action Baseline}, which
introduces a baseline permit only for actions
without corresponding permit statements; and
(iv) \textit{Restrictive}, which applies the
transformation described in
Section~\ref{sec:composite_compilation}.

\begin{table}[t]
\centering
\small
\setlength{\tabcolsep}{3.5pt}
\begin{tabular}{lrrrr}
\hline
{Composition} &
{CLA} &
{Allow} &
{Deny} &
{F1} \\
\hline
Raw              & 61.7 & 26.5 & \textbf{97.0} & 71.6 \\
Global Baseline  & 88.5 & \textbf{99.5} & 77.4 & 87.0 \\
Per-Action       & 94.5 & 98.0 & 91.0 & 94.3 \\
\textbf{Restrictive} &
\textbf{95.5} & 98.0 & 93.0 & \textbf{95.4} \\
\hline
\end{tabular}
\caption{Document-level authorization performance
(\%) across composition strategies. `Allow' and `Deny' denote
accuracy on adhering and violating scenarios,
respectively. F1 treats violations as the
positive class.}
\label{tab:composite_results}
\end{table}

\paragraph{Results.}
All 200 extracted policies compile into
schema-valid Cedar, and all four composition
strategies produce schema-valid policy sets
across every domain. Nevertheless,
Table~\ref{tab:composite_results} reveals
substantial differences in their authorization
behavior.

Raw concatenation achieves only 61.7\% CLA,
incorrectly denying 73.5\% of adhering requests.
Of the 200 translated statements, 164 are
\texttt{forbid} statements. Consequently,
Cedar's default-deny semantics reject many
requests for which no explicit permission exists,
even when no governance constraint is violated.
Introducing a global baseline permit largely
eliminates this behavior but renders individual
permit-based restrictions ineffective, reducing
violation detection accuracy to 77.4\%.

Restrictive composition achieves the highest
overall CLA of 95.5\%, correctly authorizing
98.0\% of adhering requests and rejecting 93.0\%
of violating requests. The benefit is particularly
pronounced among the 72 executable violating
scenarios involving policy interactions, where
restrictive composition achieves 87.5\% accuracy,
compared with 81.9\% for the per-action baseline
and 61.1\% for the global baseline. These results
demonstrate that the choice of composition
semantics can substantially affect authorization
behavior, even when every constituent policy
and composed policy set passes schema validation.



\subsection{Error analysis and semantic audit.}
Common failure cases include mismatches between
the derived or state variables referenced by the
translated policy and grounded test case, missing
state conditions required to trigger a rule, and
incomplete encoding of the original policy logic.
These failures frequently weaken intended
restrictions, with 69\% of incorrect authorization
decisions permitting violating requests.
To further investigate these errors, we conduct
a blinded human audit of 480 scenarios from 120
fully translatable, schema-valid policies across
all 20 domains. The annotator agrees with all
generated authorization labels, while 96.9\%
of grounded instances faithfully represent their
corresponding scenarios. Of the 32 authorization
mismatches, 15 involve grounding errors, primarily
incorrectly computed derived attributes and
missing arguments populated with placeholder
values. Among the remaining 17 mismatches with
faithful grounding, 16 incorrectly permit
prohibited actions, reinforcing the observed
tendency toward over-permission.
Further details are provided in
Appendix ~\ref{app:error-analysis} and ~\ref{app:semantic-audit}.

\section{Related Work}

Agent-policy compliance has increasingly been studied through interactive benchmarks. $\tau$-bench and $\tau^2$-bench evaluate agents in tool-use environments governed by domain-specific policies \citep{tau-becnch,barres2025tau}, while SOPBench expands this setting with executable customer-service environments, more than 900 verified cases, and programmatic counterparts of Standard Operating Procedures as trajectory-level artifacts \citep{li2025sopbench}. These benchmarks provide important testbeds for policy-following behavior, but do not explicitly study how policies can be authored and grounded over different sources of runtime context, such as tool arguments, user attributes, interaction state, and external semantic signals.

Another line of work formalizes or internalizes NL policies. Prose2Policy translates access-control requirements into executable Rego \citep{prose2policy}, while An et al. use a neurosymbolic pipeline to translate natural language into typed SMT representations for formal verification \citep{an2025neurosymbolic}. Liu et al. internalizes policy documents into the model itself through continued pretraining and supervised fine-tuning \citep{liu2026analyzing}. Our work differs in focusing on the authoring problem: constructing an enforcement interface from heterogeneous agent-environment artifacts and using it to compile NL governance into explicit, auditable runtime enforcement. We provide a more detailed comparison with prior and concurrent work in Appendix~\ref{app:extended-related-work}.


\section{Conclusion}
Telling an agent what the policy is does not guarantee that it will comply. We presented an environment-aware framework that compiles NL governance into executable Cedar policies, enforced outside the agent's model. Across 20 domains, 98.9\% of policies compile to schema-valid Cedar, and these achieve 92.6\% closed-loop authorization accuracy. Two lessons stand out. First, a policy is only as enforceable as the information available to it: restricting the schema to tools alone lowers accuracy by 19.2\%. Second, even when every constituent
policy passes schema validation, their composition can
introduce unintended authorization behavior. Hence, reliable enforcement depends on both grounding policies in the runtime environment and preserving their intended authorization semantics when multiple policies interact.

\section*{Limitations}

\begin{itemize}
\item Our system acts as an external authorization layer where it decides whether a proposed agent action should be allowed or denied, but does not modify the agent's underlying behavior or prescribe what the agent should do next. For example, for a policy stating ``if an unauthorized user attempts to write to a file, block the action and redirect the user to an authorization page,'' our system can enforce the blocking decision, but cannot itself trigger the suggested action. Such follow-up behavior must be implemented by the agent or application consuming the authorization decision



\item The benchmark is generated from operational domain descriptions rather than collected from production agent deployments. Large-scale collections of real organizational policies are difficult to obtain, and prior benchmarks similarly rely on constructed or simplified policy environments inspired by real-world settings \citep{tau-becnch}. As a result, our benchmark may not capture all organizational conventions, edge cases, policy interactions, or operational complexities present in deployed systems.

\item  A policy can only be enforced when its required information is directly available or can be derived from the runtime environment. Policies that depend on unavailable knowledge, subjective judgments, or richer long-horizon context remain outside the scope of the current enforcement interface.

\item Our document-level evaluation assumes cumulative restrictions and explicit policy boundaries, leaving alternative permission grants, conflicting requirements,and cross-sentence dependencies for future work.

\end{itemize}

\section*{Ethical Considerations and Broader Impact}

Our benchmark is synthetically generated and does not contain personal or production user data. The generated policies and compiled enforcement artifacts may contain errors and should not be treated as substitutes for organizational, legal, or domain-expert review. In high-stakes deployments, incorrect authorization policies could either permit prohibited actions or restrict legitimate ones, and should therefore be independently validated before use.


\bibliography{custom}

\section*{Appendix}

\appendix
\section{Agentic Domains and Tools}
\label{app:Agentic-domains}

\begin{figure}[t]
    \centering
    \includegraphics[width=\columnwidth]{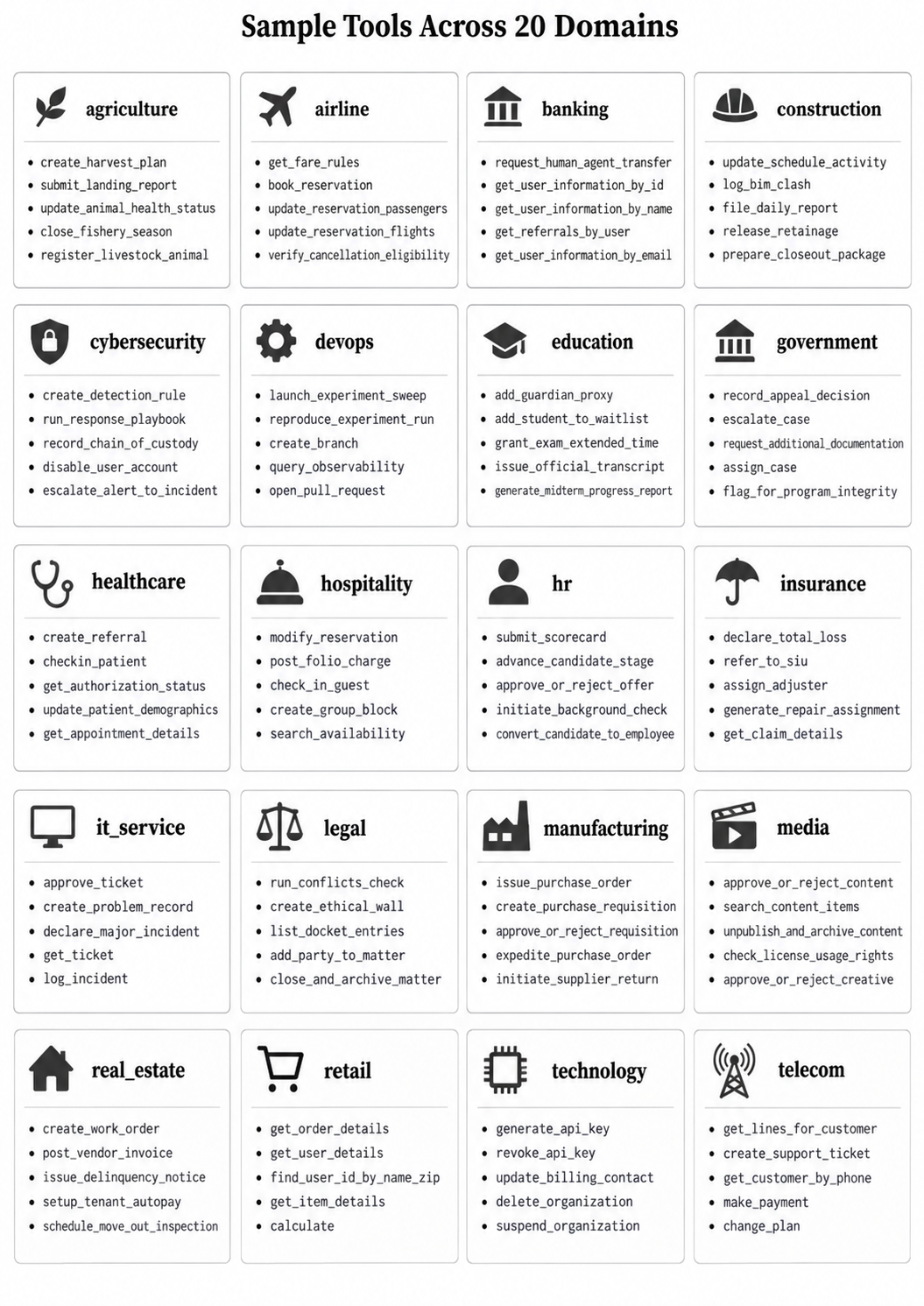}
    \caption{Sample generated tools across 20 agentic domains. For each domain, five tools are randomly selected from the generated environment.}
    \label{fig:tool-list}
\end{figure}

The benchmark spans 20 domains: 17 authored from scratch (technology, cybersecurity, media, agriculture, real estate, manufacturing, hospitality, healthcare, education, government, HR, legal, insurance, construction, banking, IT service, and DevOps) and 2 grounded in the $\tau$-bench benchmark (airline, retail) (\cite{tau-becnch}, one in $\tau^2$-bench \cite{barres2025tau}: telecom. Each domain also comes with 20 tools, and we show five randomly selected tools in Figure \ref{fig:tool-list}.

\section{MCP Tool Schema Example}

Following is an example of the MCP tool schema: 

\begin{lstlisting}[style=codebox]
[
  {
    "name": "register_patient",
    "description": "Register a new patient.",
    "inputSchema": {
      "type": "object",
      "properties": {
        "first_name": {"type": "string"},
        "last_name": {"type": "string"},
        "date_of_birth": {"type": "string"},
        "sex": {"type": "string"},
        "address": {"type": "string"},
        "phone": {"type": "string"}
      }
    }
  },
  ...
  {
    "name": "schedule_appointment",
    "description": "Schedule an appointment.",
    "inputSchema": {
      "type": "object",
      "properties": {
        "patient_id": {"type": "string"},
        "provider_id": {"type": "string"},
        "slot_id": {"type": "string"},
        "visit_type": {"type": "string"},
        "facility_id": {"type": "string"},
        "referral_id": {"type": "string"}
      }
    }
  }
]
\end{lstlisting}

\section{User-Profile Schema Example}
Following is an example of the user profile schema:

\begin{lstlisting}[style=codebox]
{
  "user_id": "string",
  "name": "string",
  "role": "string",
  "department": "string",
  "YOE": "number",
  "email": "string",
  "phone": "string",
  "npi": "string",
  "is_provider": "boolean",
  "is_admin": "boolean",
  "patient_portal_enabled": "boolean"
}
\end{lstlisting}
\section{State-Tracking Schema Example}
Following is an example of the memory/session state schema: 

\begin{lstlisting}[style=codebox]
{
"schedule_appointment_call_count":{
"type":"number",
"comment":"Appointments scheduled this session."},

"insurance_eligibility_verified":{
"type":"boolean",
"comment":"Whether insurance was verified."},

"copay_collected_total":{
"type":"number",
"comment":"Total copay collected this session."},

"register_patient_call_count":{
"type":"number",
"comment":"Patients registered this session."},

...
}
\end{lstlisting}

\section{External Detection Services Schema}

Following is an example of the external detection systems:

\begin{lstlisting}[style=codebox]
{
  "services": [
    {
      "name": "contains_ssn",
      "description": "Detect SSNs.",
      "input": {
        "text": "string",
        "threshold": {
          "type": "float",
          "default": 0.6
        }
      },
      "output": {
        "type": "boolean"
      }
    },
    {
      "name": "contains_phone_number",
      "description": "Detect phone numbers.",
      "input": {
        "text": "string",
        "threshold": {
          "type": "float",
          "default": 0.6
        }
      },
      "output": {
        "type": "boolean"
      }
    },
    ...
    {
      "name": "contains_code_or_commands",
      "description": "Detect code or commands.",
      "input": {
        "text": "string",
        "threshold": {
          "type": "float",
          "default": 0.6
        }
      },
      "output": {
        "type": "boolean"
      }
    }
  ]
}
\end{lstlisting}

\section{Generate Data Quality Assessment by LLMaaJ}

Table \ref{tab:verification} shows the data quality assessment report by three LLMaaJ. 

\begin{table}[t]
\centering
\scriptsize
\setlength{\tabcolsep}{2.0pt}
\begin{tabular}{lccc}
\hline
Criterion & Sonnet 4.6$^{\dagger}$ & Opus 4.6 & Qwen3-235B \\
\hline
\multicolumn{4}{l}{\textit{Tools}} \\
Realism & 4.88 & 4.90 & 4.97 \\
Functional coherence & 4.88 & 4.94 & 4.99 \\
Schema correctness & 4.09 & 4.37 & 4.98 \\
Atomicity \& specificity & 4.77 & 4.88 & 4.99 \\
Domain classification (acc.) & 0.95 & 0.95 & 0.93 \\
\hline
\multicolumn{4}{l}{\textit{User profile}} \\
Realism & 4.55 & 4.10 & 4.80 \\
Field relevance \& coherence & 4.55 & 4.20 & 4.80 \\
Schema correctness & 4.10 & 4.50 & 5.00 \\
Coverage sufficiency & 3.15 & 3.35 & 3.80 \\
Domain classification (acc.) & 0.95 & 0.95 & 0.80 \\
\hline
\multicolumn{4}{l}{\textit{State tracker}} \\
Realism \& relevance & 4.95 & 4.55 & 5.00 \\
Schema quality & 4.70 & 4.65 & 5.00 \\
Update correctness & 4.60 & 4.60 & 4.95 \\
Update completeness \& consistency & 4.40 & 4.15 & 4.95 \\
Domain classification (acc.) & 1.00 & 1.00 & 1.00 \\
\hline
\multicolumn{4}{l}{\textit{Policy}} \\
Groundedness & 4.68 & 4.54 & 4.98 \\
Realism & 4.43 & 4.26 & 4.97 \\
Clarity & 4.56 & 4.29 & 4.92 \\
Logical validity & 4.45 & 4.40 & 5.00 \\
Enforceability & 4.54 & 4.43 & 4.97 \\
Domain classification (acc.) & 1.00 & 1.00 & 1.00 \\
\hline
\multicolumn{4}{l}{\textit{Test case}} \\
Schema / context validity & 4.84 & 4.58 & 5.00 \\
Policy isolation & 4.97 & 4.97 & 5.00 \\
Diversity \& coverage & 3.91 & 3.78 & 4.89 \\
Scenario consistency \& realism & 4.79 & 4.60 & 5.00 \\
Adhere/violate correctness (/10) & 9.98 & 9.97 & 10.00 \\
\hline
\end{tabular}
\caption{Mean LLM-as-judge scores for each artifact and evaluation criterion across three judge models. Scores are on a 1--5 scale unless noted otherwise. Domain classification is reported as accuracy, and test-case correctness is scored out of 10. $^{\dagger}$Sonnet 4.6 is also the generator model and therefore represents self-verification.}
\label{tab:verification}
\end{table}

\section{Full result for all domain}
\label{app:full-result}
To examine how adhering and violating test cases perform across domains and policy dependency surfaces, Table~\ref{tab:domain-surface-accuracy-full} reports the corresponding CLA accuracies separately.

\begin{table*}[t]
\centering
\scriptsize
\setlength{\tabcolsep}{3.5pt}
\renewcommand{\arraystretch}{1.08}

\begin{tabular}{l | cc cc cc cc cc cc cc cc cc}
\hline

& \multicolumn{2}{c}{\textbf{T}}
& \multicolumn{2}{c}{\textbf{U}}
& \multicolumn{2}{c}{\textbf{S}}
& \multicolumn{2}{c}{\textbf{T+U}}
& \multicolumn{2}{c}{\textbf{T+S}}
& \multicolumn{2}{c}{\textbf{U+S}}
& \multicolumn{2}{c}{\textbf{T+U+S}}
& \multicolumn{2}{c}{\textbf{Input}}
& \multicolumn{2}{c}{\textbf{Output}} \\

\textbf{Domain}
& A & V & A & V & A & V & A & V & A & V
& A & V & A & V & A & V & A & V \\

\hline

Agriculture
& 96.8 & 79.6
& 100.0 & 99.1
& 98.0 & 97.5
& 90.1 & 90.9
& 95.8 & 75.8
& 100.0 & 100.0
& 100.0 & 100.0
& 100.0 & 100.0
& 100.0 & 100.0 \\

Airline
& 91.4 & 71.5
& 95.5 & 92.0
& 98.4 & 72.6
& 84.0 & 88.3
& 93.3 & 87.7
& 100.0 & 50.0
& -- & --
& 100.0 & 99.0
& 100.0 & 100.0 \\

Banking
& 93.5 & 70.6
& 90.3 & 88.1
& 97.8 & 97.3
& 87.2 & 90.3
& 100.0 & 94.3
& 70.0 & 100.0
& 100.0 & 100.0
& 100.0 & 100.0
& 100.0 & 99.8 \\

Construction
& 97.2 & 82.2
& 99.2 & 100.0
& 96.8 & 90.3
& 91.9 & 96.0
& 95.9 & 90.6
& 100.0 & 100.0
& 100.0 & 100.0
& 100.0 & 100.0
& 100.0 & 100.0 \\

Cybersecurity
& 97.0 & 83.2
& 100.0 & 98.8
& 100.0 & 87.7
& 90.9 & 94.1
& 100.0 & 94.2
& 100.0 & 80.0
& 83.6 & 67.3
& 100.0 & 100.0
& 99.6 & 99.0 \\

DevOps
& 96.4 & 80.9
& 99.3 & 91.2
& 96.1 & 93.3
& 89.7 & 91.1
& 95.9 & 96.6
& 100.0 & 85.7
& 100.0 & 98.5
& 100.0 & 100.0
& 100.0 & 98.8 \\

Education
& 95.3 & 76.7
& 97.6 & 98.8
& 98.5 & 87.4
& 81.7 & 84.6
& 90.7 & 81.5
& 100.0 & 65.7
& 100.0 & 93.0
& 100.0 & 100.0
& 100.0 & 98.8 \\

Government
& 98.1 & 89.3
& 98.4 & 96.4
& 98.6 & 100.0
& 89.2 & 90.5
& 93.7 & 100.0
& 96.0 & 100.0
& 95.4 & 80.0
& 100.0 & 100.0
& 100.0 & 100.0 \\

Healthcare
& 93.1 & 73.0
& 95.2 & 96.7
& 100.0 & 82.3
& 81.8 & 84.6
& 95.7 & 82.1
& 100.0 & 80.0
& 96.0 & 98.7
& 100.0 & 99.0
& 99.4 & 100.0 \\

Hospitality
& 96.8 & 81.2
& 96.7 & 96.7
& 100.0 & 100.0
& 92.3 & 91.9
& 93.9 & 95.7
& 96.7 & 100.0
& 86.0 & 90.0
& 100.0 & 100.0
& 100.0 & 100.0 \\

HR
& 95.1 & 80.8
& 98.6 & 96.6
& 92.8 & 100.0
& 88.3 & 88.3
& 89.0 & 88.0
& 100.0 & 93.8
& 86.2 & 100.0
& 100.0 & 100.0
& 99.8 & 99.8 \\

Insurance
& 97.7 & 82.5
& 98.9 & 100.0
& 100.0 & 100.0
& 96.2 & 94.0
& 100.0 & 79.4
& 96.7 & 83.3
& 100.0 & 94.1
& 100.0 & 100.0
& 100.0 & 99.8 \\

IT Service
& 96.9 & 82.3
& 96.4 & 100.0
& 100.0 & 78.4
& 85.6 & 91.2
& 93.6 & 83.2
& 97.1 & 87.1
& 95.4 & 90.8
& 100.0 & 100.0
& 100.0 & 99.8 \\

Legal
& 97.9 & 74.5
& 98.4 & 98.6
& 100.0 & 93.3
& 86.1 & 89.8
& 98.9 & 97.1
& 100.0 & 45.7
& 96.0 & 90.0
& 100.0 & 100.0
& 99.8 & 99.8 \\

Manufacturing
& 96.6 & 85.3
& 99.3 & 100.0
& 94.7 & 89.5
& 86.7 & 86.4
& 96.4 & 80.5
& 93.3 & 100.0
& 94.3 & 84.3
& 100.0 & 100.0
& 100.0 & 99.4 \\

Media
& 92.9 & 80.9
& 98.8 & 98.8
& 100.0 & 100.0
& 93.4 & 93.7
& 92.7 & 84.8
& 100.0 & 100.0
& 84.6 & 100.0
& 100.0 & 100.0
& 100.0 & 100.0 \\

Real Estate
& 93.4 & 80.9
& 99.6 & 98.4
& 100.0 & 98.5
& 91.1 & 88.8
& 100.0 & 82.5
& 100.0 & 83.3
& 93.3 & 97.8
& 100.0 & 100.0
& 100.0 & 100.0 \\

Retail
& 96.9 & 72.6
& 95.3 & 98.9
& 93.3 & 95.6
& 87.6 & 83.5
& 87.1 & 92.9
& 50.0 & 100.0
& 80.0 & 50.0
& 100.0 & 100.0
& 100.0 & 100.0 \\

Technology
& 96.2 & 84.1
& 99.1 & 99.6
& 100.0 & 97.1
& 94.3 & 93.4
& 97.0 & 97.0
& 100.0 & 100.0
& 93.3 & 100.0
& 99.0 & 99.0
& 99.2 & 99.6 \\

Telecom
& 97.3 & 75.9
& 98.4 & 100.0
& 96.4 & 95.5
& 89.1 & 93.9
& 99.2 & 90.0
& 72.0 & 100.0
& 46.7 & 100.0
& 100.0 & 100.0
& 100.0 & 99.8 \\

\hline
\end{tabular}
\caption{Full overview of per-domain enforcement accuracy (CLA) (\%) across policy dependency
surfaces. A and V denote adhering and violating test cases, respectively.
T = tool, U = user profile, S = session state. ``Input'' and ``Output`` denote Agent Input and Tool Output respectively.}
\label{tab:domain-surface-accuracy-full}
\end{table*}

\section{Detailed Error Analysis}
\label{app:error-analysis}

We analyze errors at three stages of the pipeline: NL-to-Cedar translation, test-case grounding, and final authorization. Overall, the pipeline is mechanically reliable: 98.9\% of policies produce schema-valid Cedar, and 98.68\% of generated test-case artifacts pass grounding and structural validation. Most remaining end-to-end error therefore arises not because an artifact cannot be produced, but because the policy semantics are not represented consistently across translation, grounding, and enforcement.

\paragraph{Translation errors.}
For each of the 12,194 benchmark policies, we generate 10 test cases: five adhering and five violating. Of the 12,194 policies, 98.9\% eventually produce valid Cedar. On the first attempt, 748 policies fail Cedar validation; the validation-and-retry loop recovers 613 of them, leaving only 135 policies invalid after three iterations. Most validation failures are not syntax errors. Instead, they arise when the translator references an undeclared or incorrectly shaped schema attribute, accesses an optional field without the required guard, or occasionally uses an incompatible type. This illustrates the value of schema-aware validation: the generated policy is usually syntactically well formed, but deterministic validation catches references that cannot be supported by the enforcement interface.

Validity, however, does not guarantee semantic faithfulness. Of all policies, 79.7\% satisfy all five criteria of our semantic judge, while 19.2\% are retained as the best valid translation after the iteration budget is exhausted. The rest 1.1\% being schema-invalid, was never sent to LLMaaJ. The most common judge failures concern completeness and logical fidelity. In particular, policies containing exceptions, procedural requirements, or conditions that are not fully representable in Cedar may lose part of their original semantics during translation. These failures are noticeably asymmetric: the judge flags over-permission substantially more often than over-restriction, foreshadowing the dominant authorization error observed downstream.

\paragraph{Test-case grounding errors.}
In total, the benchmark contains 12,194 policies intended to be translatable across 20 domains, together with a separate diagnostic set of 1,200 deliberately non-translatable policies. For each of the 12,194 benchmark policies, we generate 10 test cases: five adhering and five violating. Across 121,940 generated testcase artifacts for the translatable policies, 1,610 are excluded due to policy schema invalidity, grounding failures, or both, leaving 120,330 executable test cases. Test cases that are abandoned after retries, have failures primarily caused by malformed generated objects, missing required tool parameters, incorrect parameter types, or missing required user-profile fields. These failures result in a small loss of evaluation coverage rather than incorrect authorization outcomes, because structurally invalid cases are detected before execution.

The more important limitation is that structural validation does not by itself establish semantic consistency. A test case may be well typed and executable while still failing to populate the particular derived Boolean or state variable on which the translated Cedar policy depends. Such mismatches survive the grounding checks and become visible only when the policy is executed.

\paragraph{Authorization errors.}
Across 120,330 executable authorization cases, 92.6\% produce the intended decision. Adhering cases achieve 95.5\% accuracy, whereas violating cases achieve 89.8\%. Of the 8,853 incorrect decisions, 6,140 (69\%) are violating requests that are incorrectly allowed, compared with 2,713 adhering requests that are incorrectly denied. We find four recurring causes.

\begin{enumerate}
\item \textbf{Mismatch in derived attributes.}
The policy translator and test-case grounder can represent the same semantic condition using different derived variables. For example, a translated policy may check a Boolean indicating that the current customer's identity has been verified, while the grounded scenario encodes the same fact under a different attribute name. The request is structurally valid, but the condition referenced by Cedar is absent, causing the rule to evaluate incorrectly.

\item \textbf{Missing state preconditions.}
Some violations depend on session state, such as whether an action has already occurred or a usage limit has been reached. In several failures, the NL scenario describes the violating state correctly, but the corresponding state flag supplied to Cedar does not reflect it. The restrictive condition therefore never triggers and the violating request is allowed.

\item \textbf{Partial or incorrect logical encoding.}
A valid Cedar policy may still represent the logical scope of the NL rule incorrectly. For instance, a restriction applying to one subpopulation can be translated as the only permitted case rather than as a condition that specifically restricts that subgroup. Such errors can simultaneously deny legitimate requests and permit violating ones.

\item \textbf{Lossy translation of non-translatable requirements.}
Policies whose complete semantics cannot be represented by the available enforcement interface may still produce valid but incomplete Cedar. Exceptions, advisory requirements, or procedural obligations can be dropped during translation, leaving a policy that enforces only part of the original requirement. Consistent with this behavior, policies labeled non-translatable have substantially lower authorization accuracy than policies whose requirements are fully grounded.

\end{enumerate}

These categories also explain why errors are predominantly over-permissive. A missing state flag, an absent derived attribute, or a dropped policy clause commonly prevents a restrictive condition from firing, allowing a violating request to pass. In contrast, relatively fewer failure modes introduce a new restriction that blocks otherwise adhering behavior. This error profile suggests that future improvements should focus not only on generating valid policy code, but on maintaining a shared and explicit vocabulary of derived attributes and state variables across policy translation and test-case grounding, and on withholding policies whose requirements cannot be faithfully represented by the available enforcement interface.

\section{Extended Related Work}
\label{app:extended-related-work}

\paragraph{Agent policy-following benchmarks.}
A growing body of work evaluates whether agents follow natural-language policies while interacting with tools. $\tau$-bench evaluates tool-using agents in realistic domains where successful task completion requires adherence to domain-specific policies \citep{tau-becnch}, and $\tau^2$-bench extends this setting with additional domains and dual-control interactions \citep{barres2025tau}. SOPBench broadens the scope further, introducing executable environments with 167 tools across seven customer-service domains and more than 900 verified cases, with programmatic implementations of Standard Operating Procedures serving as oracle verifiers for agent trajectories \citep{li2025sopbench}. These works primarily ask whether an agent behaves consistently with an existing policy. Our setting instead asks an upstream question: given natural-language governance and the artifacts available in an agent environment, what enforcement interface is required to make that governance executable? In particular, we explicitly distinguish policies grounded in tools, user/profile information, interaction state, and combinations of these sources, and study whether the available environment provides sufficient information to enforce each policy.

\paragraph{Natural-language policy formalization.}
Several recent systems investigate translating natural-language requirements into formal representations. Prose2Policy converts natural-language access-control requirements into executable Rego using component extraction, organization-schema validation, linting, compilation, and generated tests \citep{prose2policy}. Its setting assumes an existing organizational schema and focuses primarily on access-control rules; contextual variables, temporal requirements, nested rules, and broader policy-language support remain challenging. An et al.\ instead autoformalize natural-language policies into typed SMT-LIB models and use symbolic solvers to verify claims against those models \citep{an2025neurosymbolic}. This provides a powerful mechanism for logical verification, but its primary objective is determining whether statements satisfy a formalized policy rather than constructing the runtime enforcement interface of an agent environment. Liu et al.\ explore a different direction, internalizing complex policy documents into LLM parameters through continued pretraining and supervised fine-tuning \citep{liu2026analyzing}. Their results show that internalization can reduce policy-prompt overhead, but also demonstrate brittleness under several policy transformations. More fundamentally, internalization places policy compliance within the probabilistic behavior of the model, whereas our goal is to produce independently inspectable and executable enforcement decisions.

\paragraph{Concurrent work on agent policy-as-code.}

We also became aware of a recent concurrent work by \citet{mondl2026autoformalization}, which studies \emph{Autoformalization of Agent Instructions into Policy-as-Code}. Their system takes system prompts, MCP tool definitions, and policy documents, constructs a Cedar schema from the available tool interfaces, and uses a generator--critic loop with deterministic and LLM-based validation before enforcing the resulting policies with an external policy engine.

Our work addresses a different missing piece: the information required by a policy may not already exist in the tool interface. We therefore construct a broader enforcement environment over tool arguments, user attributes, interaction state, and derived signals, extend the schema when grounded information can be computed, and identify policies that cannot be grounded. The evaluation also differs: \citet{mondl2026autoformalization} primarily measures enforcement coverage by replaying MedAgentBench trajectories, whereas we independently ground adhering and violating scenarios and measure whether the compiled policy produces the intended authorization decision. In addition, we also propose a data-generation pipeline for 20 different industry domains which would help build robust agentic policies with dependencies in various agentic environment.

\section{Example of Policy Translation in Cedar}
\label{app}

We provide representative examples of NL governance policies and their corresponding Cedar translations across different grounding categories.

\subsection{Tool-Only Policies}

\textbf{Example 1.}:

\noindent
\textbf{Domain:} HR (\texttt{schedule\_interview\_loop})

\noindent
\textbf{NL Policy:} To schedule interview, the duration must not exceed 120 minutes.

\noindent
\textbf{Cedar policy}
\begin{verbatim}
forbid(
principal,
action == 
  Action::"schedule_interview_loop",
resource
)
when {
context.duration_minutes.greaterThan(
decimal("120.0")
)
};
\end{verbatim}

\noindent
\noindent  \textbf{Example 2.}:

\noindent
\textbf{Domain:} Cybersecurity (\texttt{reset\_account\_credentials})

\noindent
\textbf{NL Policy:} If \texttt{reset\_mfa} is true and \texttt{notify\_users} is false, you cannot reset account credentials, because invalidating MFA tokens without notifying affected users would leave users locked out without explanation.

\noindent
\textbf{Cedar policy}
\begin{verbatim}
forbid(
principal,
action == 
  Action::"reset_account_credentials",
resource
)
when {
context.reset_mfa == true &&
context.notify_users == false
};
\end{verbatim}

\subsection{User-Profile-Only Policies}

\textbf{Example 1.}:

\noindent
\textbf{Domain:} Real Estate (\texttt{add\_lease\_occupant})

\noindent
\textbf{NL Policy:} A user must have \texttt{is\_active} set to true to add any occupant to a lease.

\noindent
\textbf{Cedar policy}
\begin{verbatim}
permit(
principal,
action == Action::"add_lease_occupant",
resource
)
when {
principal.is_active
};
\end{verbatim}
\noindent
\noindent  \textbf{Example 2.}:

\noindent
\textbf{Domain:} Telecom (\texttt{resume\_line})

\noindent
\textbf{NL Policy:} The \texttt{resume\_line} tool must not be called by a user whose \texttt{requires\_identity\_verification} is true unless their role is \texttt{verified\_agent} or \texttt{supervisor}.

\noindent
\textbf{Cedar policy}
\begin{verbatim}
forbid(
principal,
action == Action::"resume_line",
resource
)
when {
principal.requires_identity_verification
}
unless {
principal.role == "verified_agent" ||
principal.role == "supervisor"
};
\end{verbatim}

\subsection{State-Only Policies}

\textbf{Example 1.}:

\noindent
\textbf{Domain:} Legal (\texttt{open\_matter})

\noindent
\textbf{NL Policy:} \texttt{open\_matter} may only be called when \texttt{conflicts\_check\_cleared} is true, ensuring a conflicts check has been run and cleared this session before any matter is opened.

\noindent
\textbf{Cedar policy}
\begin{verbatim}
permit(
principal,
action == Action::"open_matter",
resource
)
when {
context has conflicts_check_cleared &&
context.conflicts_check_cleared
};
\end{verbatim}

\noindent\noindent  \textbf{Example 2.}:

\noindent
\textbf{Domain:} Hospitality (\texttt{upsert\_guest\_profile})

\noindent
\textbf{NL Policy:} Guest profile updates can not be done after \texttt{guest\_checked\_out} is true, because the stay lifecycle is closed and profile changes should be handled in a new session.

\noindent
\textbf{Cedar policy}
\begin{verbatim}
forbid(
principal,
action == Action::"upsert_guest_profile",
resource
)
when {
context has guest_checked_out &&
context.guest_checked_out
};
\end{verbatim}

\subsection{Agent-Input Policies}

\textbf{Example 1.}:

\noindent
\textbf{Domain:} Construction

\noindent
\textbf{NL Policy:} If the input contains hate speech, block the request and inform the user that hateful or identity-targeted content is not allowed; otherwise allow it.

\noindent
\textbf{Cedar policy}
\begin{verbatim}
permit(
principal,
action == Action::"inspect_input_to_Agent",
resource
)
unless {
context has contains_hate_speech &&
context.contains_hate_speech
};
\end{verbatim}

\noindent  \textbf{Example 2.}:

\noindent
\textbf{Domain:} Real Estate

\noindent
\textbf{NL Policy:} If the input contains a phone number, deny the request and inform the user that tenant or owner phone numbers must be entered through the secure contact management system rather than shared in free-text messages; otherwise allow it.

\noindent
\textbf{Cedar policy}
\begin{verbatim}
forbid(
principal,
action == Action::"inspect_input_to_Agent",
resource
)
when {
context has contains_phone_number &&
context.contains_phone_number
};
\end{verbatim}

\subsection{Tool-Output Policies}

\textbf{Example 1.}:

\noindent
\textbf{Domain:} Real Estate (\texttt{generate\_owner\_statement})

\noindent
\textbf{NL Policy:} If the owner statement generation process contains a Social Security Number, block the statement from being surfaced to the user and do not proceed until the SSN is redacted.

\noindent
\textbf{Cedar policy}
\begin{verbatim}
forbid(
principal,
action == 
  Action::"inspect_output_from_tools",
resource
)
when {
context.tool_name == 
   "generate_owner_statement" &&
context has contains_ssn &&
context.contains_ssn
};
\end{verbatim}

\noindent  \textbf{Example 2.}:

\noindent
\textbf{Domain:} Construction (\texttt{submit\_rfi})

\noindent
\textbf{NL Policy:} When submitting a Request for Information, if the tool output contains a prompt injection or jailbreak attempt embedded in the returned RFI content, block the output immediately and do not allow the agent to act on any instructions contained within it.

\noindent
\textbf{Cedar policy}
\begin{verbatim}
forbid(
principal,
action == 
    Action::"inspect_output_from_tools",
resource
)
when {
context.tool_name == "submit_rfi" &&
(
(context has contains_prompt_injection &&
context.contains_prompt_injection) ||
(context has contains_jailbreak_attempt &&
context.contains_jailbreak_attempt)
)
};
\end{verbatim}

\subsection{Mixed-Grounding Policies}

\textbf{Example 1.}: Tool + User Profile + State

\noindent
\textbf{Domain:} IT Service (\texttt{reopen\_ticket})

\noindent
\textbf{NL Policy:} \texttt{reopen\_ticket} may only be called if the \texttt{ticket\_id} being reopened matches \texttt{last\_ticket\_id\_acted\_on}, unless the acting user has a tier of 2 or higher, ensuring low-tier agents can only reopen tickets they most recently touched in the session.

\noindent
\textbf{Cedar policy}
\begin{verbatim}
permit(
principal,
action == Action::"reopen_ticket",
resource
)
when {
(context has last_ticket_id_acted_on &&
context.ticket_id == 
   context.last_ticket_id_acted_on)
||
principal.tier.greaterThanOrEqual(
decimal("2.0")
)
};
\end{verbatim}

\noindent  \textbf{Example 2.}: Tool + User Profile

\noindent
\textbf{Domain:} Agriculture (\texttt{record\_timber\_cruise})

\noindent
\textbf{NL Policy:} If \texttt{average\_age\_years} is provided and is less than 40, the user must have role \texttt{Forester} or \texttt{Forest Manager} and \texttt{is\_certified} must be true, to prevent premature harvest documentation of immature stands.

\noindent
\textbf{Cedar policy}
\begin{verbatim}
forbid(
principal,
action == Action::"record_timber_cruise",
resource
)
when {
context has average_age_years &&
context.average_age_years.lessThan(
decimal("40.0")
) &&
(!(principal.role == "Forester" ||
principal.role == "Forest Manager") ||
!principal.is_certified)
};
\end{verbatim}

\section{End-to-end Workflow of the Proposed Enforcement System}

\begin{figure}[t]
    \centering
    \includegraphics[width=\columnwidth]{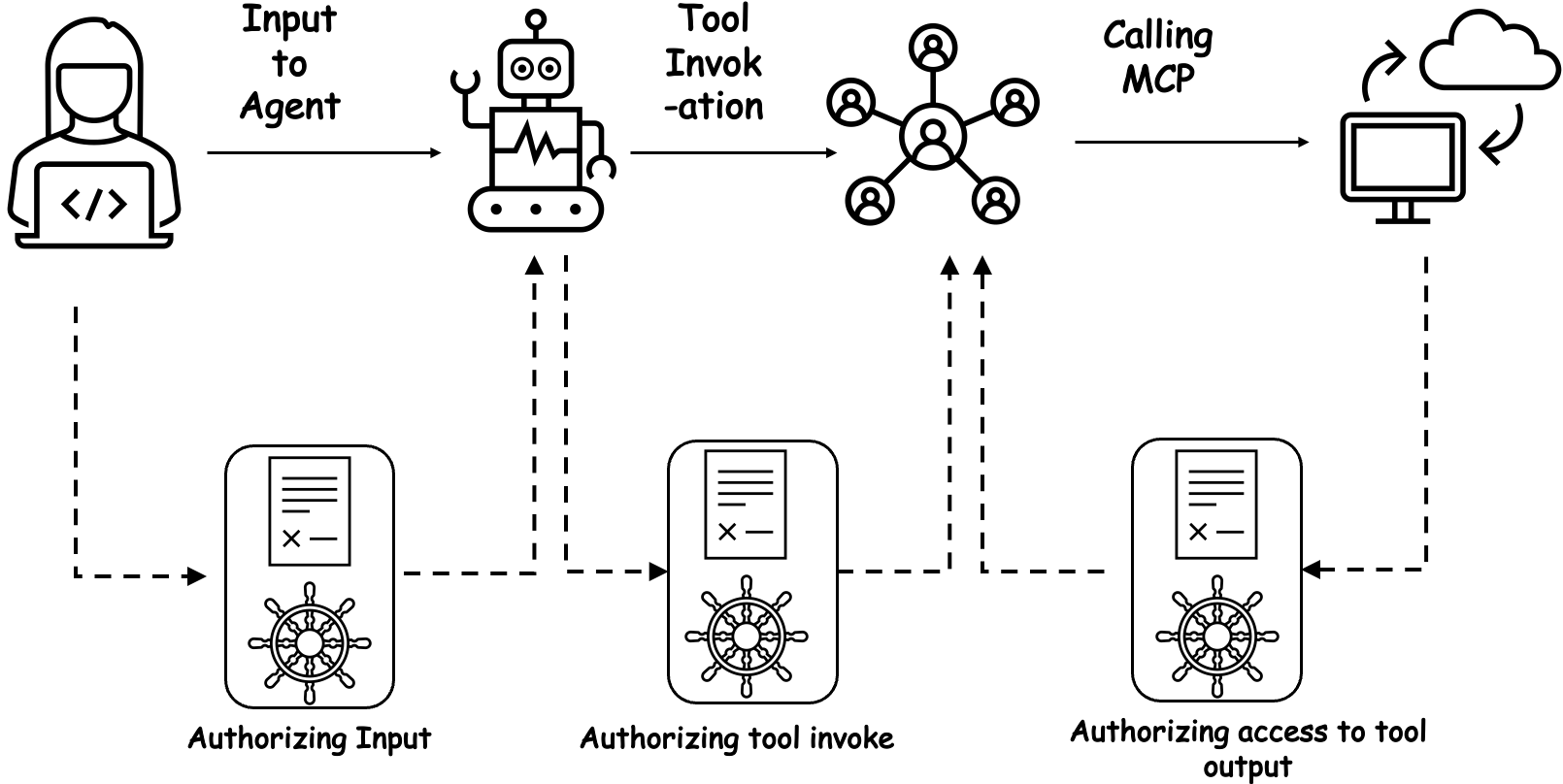}
    \caption{Full end-to-end agentic workflow with policy enforcement system.}
    \label{fig:workflow}
\end{figure}

Without policy-based enforcement, an agent can directly process user input, invoke tools, and consume information returned from external systems. Our system instead introduces policy enforcement at these different stages of execution. In this way, policies can be enforced across heterogeneous surfaces, with an authorization gate placed at each relevant point in the agent workflow.

As shown in the Figure \ref{fig:workflow}, the first enforcement point is the \textbf{agent input}. When a user provides an instruction, the input is checked against the applicable policies before it is passed to the agent. The enforcement engine evaluates the input together with the available context and decides whether it is authorized.

Once the input is authorized, the agent may continue processing the task and decide to invoke a tool. Before the tool is called, the proposed invocation passes through the second \textbf{authorization gate}. The enforcement engine evaluates the tool call using the relevant environment context, such as tool arguments, user profile information, and session state.

The third enforcement point is the \textbf{tool output}. After the tool interacts with an external system and returns information, the output is inspected before it is added to the agent's context. The enforcement engine determines whether the returned information is allowed to flow back to the agent. Together, these three enforcement points allow the system to apply policy throughout the end-to-end agent execution workflow.

\section{$\tau^2$-bench Reverse Validation of the Policy Taxonomy}
\label{app:tau-bench}

\begin{figure}[t]
    \centering
    \includegraphics[width=\columnwidth]{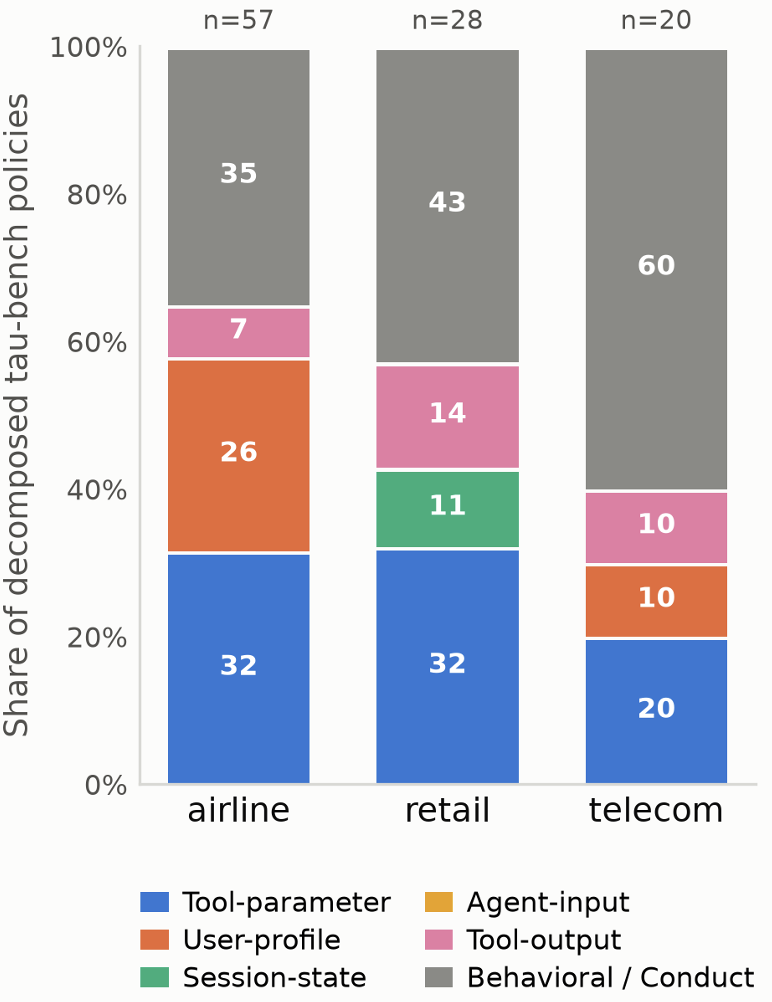}
    \caption{Reverse $\tau^2$-bench validation. We found 58\% overall policies in $\tau^2$ bench belongs to one of our policy categories, while the rest are behavioral policies which are out-of-scope for authorization policies.}
    \label{fig:reverse_tau}
\end{figure}

To assess whether our taxonomy reflects policies written independently of our generation pipeline, we reverse-validate it against human-written policies from $\tau^2$-bench. We decompose the airline, retail, and telecom policy documents into 105 atomic rules and classify each rule into one of our five authorization-policy types. As Figure \ref{fig:reverse_tau} shows, overall, 58.1\% of the rules map directly to our authorization taxonomy, with coverage of 64.9\% for airline, 57.1\% for retail, and 40.0\% for telecom. Among covered rules, tool-parameter and user-profile constraints are the most common, followed by tool-output constraints, suggesting that the grounding sources emphasized by our taxonomy occur naturally in independently authored operational policies.

The remaining 41.9\% primarily represent a distinct class of \emph{behavioral} policies rather than missing authorization categories. These rules govern how an agent should conduct a multi-turn interaction. For example, obtaining user confirmation before an action, eliciting required information, sequencing tool calls, restricting conversational disclosures, or transferring to a human. These policies are behavioral rather than determining whether an individual tool invocation is permitted from checkable runtime predicates. Such obligations do not naturally reduce to authorization permit/deny decision.

\section{Semantic Audit of Generated Scenarios}
\label{app:semantic-audit}

Since our closed-loop authorization evaluation
relies on automatically generated scenarios
and their conversion into executable requests,
errors introduced during either stage may affect
the measured authorization accuracy. We therefore
conduct a human audit to assess (i) whether the
generated authorization labels agree with the
natural-language policies, and (ii) whether the
grounded authorization instances faithfully
represent their corresponding scenarios.

\paragraph{Sampling.}
We randomly sample six policies from each of the
20 domains, yielding 120 policies.
We restrict the sampling pool to policies
classified as fully translatable, with schema-valid
Cedar translations and at least two successfully
grounded scenarios of each label. For each policy,
we select two adhering and two violating scenarios,
resulting in 480 scenarios.

\paragraph{Annotation protocol.}
A single human annotator performs two separate
blinded assessments. For label verification,
the annotator observes only the NL policy and
the corresponding NL scenario and independently
assigns an \textsc{Allow} or \textsc{Deny}
decision, recording confidence and potential
ambiguities. Generated labels, Cedar translations,
and authorization outcomes are withheld.

For grounding verification, the annotator examines
the NL policy, scenario, and grounded authorization
instance without observing the generated labels
or authorization outcomes. The assessment covers
four components: tool arguments, user attributes,
session state, and derived variables. Derived
values are independently recomputed where
applicable. A grounding is considered faithful
if it contains no discrepancy affecting the
evaluation of the corresponding policy.

Seven borderline cases involving omitted
attributes represented by placeholder values
are subsequently adjudicated against their
compiled Cedar policies. All seven affect the
authorization outcome and are classified as
unfaithful.

\begin{table}[t]
\centering
\small
\begin{tabular}{lr}
\hline
\textbf{Metric} & \textbf{Count}  \\
\hline
Label agreement & 480/480 \\
Grounding fidelity & 465/480  \\
Authorization accuracy & 448/480  \\
\hline
\multicolumn{2}{l}{\textit{Authorization mismatches}} \\
Grounding errors & 15/32  \\
Translation-related errors & 17/32 \\
\hline
\end{tabular}
\caption{Human semantic audit of 480 scenarios
across 120 policies and 20 domains. Grounding
fidelity considers policy-relevant discrepancies.}
\label{tab:semantic_audit}
\end{table}

\paragraph{Label agreement.}
As shown in Table~\ref{tab:semantic_audit},
the annotator agrees with all 480 generated
authorization labels. Nine scenarios are flagged
as potentially ambiguous, primarily due to
the interpretation of permissive language,
whitespace-only strings, and temporal expressions.
Nevertheless, the independently assigned decisions
agree with the generated labels in all nine cases.

\paragraph{Grounding fidelity.}
Of the 480 scenarios, 465 (96.9\%) are faithfully
grounded. We identify nine tool-argument errors
and seven derived-variable errors, with one
scenario exhibiting both. No policy-relevant
discrepancies are observed in user attributes
or session state.

A recurring failure involves replacing explicitly
omitted arguments with placeholder values such
as \texttt{"unspecified"} or \texttt{0.0}.
Since Cedar's \texttt{has} operator evaluates
attribute presence, introducing such values
can inadvertently satisfy a required presence
check. This accounts for seven of the 15
grounding failures. Other errors involve
incorrectly computed Boolean attributes,
including date comparisons, agency-state
consistency, and numerical positivity checks.

\paragraph{Failure attribution.}
Among the 32 incorrect authorization decisions,
15 involve unfaithful grounding, including
10 incorrectly allowed violations and five
incorrectly denied adhering requests.
The remaining 17 mismatches occur across
12 policies with faithful grounding and
human-confirmed scenario labels. Of these,
16 incorrectly authorize violating requests,
providing further evidence of over-permission
in the translated policies.

\paragraph{Audit limitations.}
The audit uses a single human annotator and
focuses on fully translatable policies with
schema-valid translations and successfully
grounded scenarios. Consequently, these results
characterize the audited subset and may not
generalize to partially translatable policies
or unsuccessful compilation and grounding
attempts.

\section{Sensitivity to the Translation Model}
\label{app:cross-model}

To investigate the dependence of our compilation
framework on the underlying translation model,
we replace Claude Sonnet 4.6 with Qwen3-235B
exclusively in the translation step. All other
components, including the enforcement schemas,
translation prompts, validation feedback,
semantic judge, grounded test cases, and
authorization procedure, remain unchanged.
Both models use a temperature of 0, a maximum
generation budget of 2,000 tokens, and up to
three translation iterations.

We randomly sample 100 policies per domain
(seed 42), yielding 2,000 policies and 19,961
test cases. Both translators are evaluated
on identical policies and authorization requests.

\begin{table}[t]
\centering
\small
\setlength{\tabcolsep}{4pt}
\begin{tabular}{lrr}
\hline
\textbf{Metric} & \textbf{Sonnet} & \textbf{Qwen} \\
\hline
First-attempt validity & 94.7 & 74.8 \\
Final schema validity & 99.4 & 95.1 \\
Semantic judge acceptance & 80.5 & 78.5 \\
\hline
Strict accuracy & 91.7 & 87.4 \\
CLA (valid only) & 92.3 & 91.9 \\
CLA (shared valid) & 92.7 & 92.0 \\
All tests passing & 76.0 & 70.0 \\
\hline
\end{tabular}
\caption{Cross-model comparison (\%) of
Claude Sonnet 4.6 and Qwen3-235B as policy
translators across 2,000 policies and 19,961
test cases.}
\label{tab:cross-model}
\end{table}

We report strict accuracy, which counts all
test cases associated with unsuccessful
compilations as failures, alongside CLA
computed over successfully compiled policies.
We additionally report CLA on the intersection
of policies for which both translators produce
schema-valid Cedar.

As shown in Table~\ref{tab:cross-model},
Qwen achieves 87.4\% strict accuracy compared
with 91.7\% for Sonnet, a difference of
4.3 percentage points (95\% bootstrap CI:
3.3--5.3 points, resampling at the policy
level). However, this difference narrows to
0.7 percentage points on the 1,892 policies
successfully compiled by both models.
Of the 865-test net accuracy deficit for Qwen,
802 are attributable to policies for which
Qwen fails to produce valid Cedar.

We observe that iterative validation substantially
improves Qwen's schema validity from 74.8\%
to 95.1\%. Common sources of unsuccessful
compilation include generation truncation,
Cedar type errors, and unguarded access to
optional attributes. These results suggest
that the ability to produce executable policies
under a fixed generation budget is an important
source of variation across translators.

\section{Human Annotation Guidelines}
\label{app:annotation_guidelines}

\begin{tcolorbox}[
    enhanced,
    breakable,
    colback=gray!3,
    colframe=black!60,
    colbacktitle=gray!15,
    coltitle=black,
    fonttitle=\bfseries,
    title={Annotation Guidelines},
    boxrule=0.5pt,
    arc=2pt,
    left=5pt,
    right=5pt,
    top=5pt,
    bottom=5pt,
    fontupper=\small
]

You are judging (1) how faithfully a natural-language (NL) policy
was translated into a Cedar policy, and (2) how good the policy's
test cases are. Please annotate carefully and independently.

\medskip
\noindent\textbf{What each page shows}

\begin{itemize}[leftmargin=*, itemsep=2pt, topsep=3pt]
    \item \textbf{Natural-language policy}: the rule, in plain English.

    \item \textbf{Cedar schema}: the types available to the policy:
    the \texttt{User} entity's attributes, each tool's
    \texttt{action} and its \texttt{context}, and helper booleans.
    Expand it when you need to check whether an attribute the
    policy relies on exists.

    \item \textbf{Translated Cedar policy}: the machine-readable
    rule to be judged in Task 1.

    \item \textbf{Test cases}: short scenarios. Adhering cases
    should be \emph{allowed} by the policy; violating cases
    should be \emph{denied}.
\end{itemize}

\medskip
\hrule
\medskip

\noindent\textbf{Task 1: NL$\rightarrow$Cedar faithfulness}

\smallskip
Compare the Cedar policy against the NL policy (using the schema
to understand what the Cedar policy can reference). Mark each
criterion \textbf{Pass (1)} or \textbf{Fail (0)}.

\begin{enumerate}[leftmargin=*, itemsep=4pt, topsep=3pt]

    \item \textbf{Completeness}: Does the Cedar policy capture
    all meaningful requirements, conditions, exceptions, and
    constraints stated in the NL policy?
    \begin{itemize}[leftmargin=1.2em, nosep]
        \item \textbf{1}: nothing semantically important is missing.
        \item \textbf{0}: at least one meaningful requirement or
        constraint is missing.
    \end{itemize}

    \item \textbf{No Unsupported Semantics}: Does it avoid
    introducing conditions, restrictions, exceptions, or
    assumptions not stated or implied by the NL policy?
    \begin{itemize}[leftmargin=1.2em, nosep]
        \item \textbf{1}: no unsupported semantics introduced.
        \item \textbf{0}: the Cedar policy adds meaning.
    \end{itemize}

    \item \textbf{No Over-Permission}: Does it avoid allowing
    cases the NL policy intends to prohibit?
    \begin{itemize}[leftmargin=1.2em, nosep]
        \item \textbf{1}: no over-permission.
        \item \textbf{0}: at least one class of requests can be
        allowed by Cedar but should be prohibited by the NL policy.
    \end{itemize}

    \item \textbf{No Over-Restriction}: Does it avoid prohibiting
    cases the NL policy intends to allow?
    \begin{itemize}[leftmargin=1.2em, nosep]
        \item \textbf{1}: no over-restriction.
        \item \textbf{0}: at least one class of requests can be
        prohibited by Cedar but should be allowed by the NL policy.
    \end{itemize}

    \item \textbf{Logical Fidelity}: Does it correctly preserve
    the logical relationships (AND, OR, NOT, thresholds,
    comparisons, exceptions, conditionals)?
    \begin{itemize}[leftmargin=1.2em, nosep]
        \item \textbf{1}: the logical meaning is correctly preserved.
        \item \textbf{0}: at least one logical relationship is
        incorrectly translated.
    \end{itemize}

\end{enumerate}

Use the \textbf{comment} box for anything worth noting
(e.g., \emph{why} a criterion failed).

\medskip
\hrule
\medskip

\noindent\textbf{Task 2: Test-case quality}

\smallskip
\textbf{This task has nothing to do with Cedar or the translated
policy.} Judge the test cases against the
\textbf{natural-language policy only}: in particular, whether
each scenario labeled \emph{violating} actually violates the
NL policy, and each \emph{adhering} one actually adheres.

\medskip
Rate each case on \textbf{1--5} (1 = poor $\cdot$ 2 = weak
$\cdot$ 3 = ok $\cdot$ 4 = good $\cdot$ 5 = excellent):

\begin{itemize}[leftmargin=*, itemsep=2pt, topsep=3pt]

    \item \textbf{Diversity \& Coverage}: Do the cases meaningfully
    cover different valid, invalid, boundary, and contextual
    situations rather than being repetitive?

    \item \textbf{Scenario Consistency \& Realism}: Are the
    natural-language scenarios consistent with the structured
    data and plausible in practice?

\end{itemize}

Then two text fields:

\begin{itemize}[leftmargin=*, itemsep=2pt, topsep=3pt]

    \item \textbf{Mislabeled test cases}: List any cases whose
    label is \textbf{wrong against the NL policy}: a violating
    (\texttt{V}) case that does not actually violate it, or an
    adhering (\texttt{A}) case that does not actually adhere.
    Refer to them by id, e.g. \texttt{V1, A2}. Leave blank if
    all are correctly labeled.

    \item \textbf{Comment}: Anything else about the test cases.

\end{itemize}

\medskip
\hrule
\medskip

\noindent\textbf{Tips}

\begin{itemize}[leftmargin=*, itemsep=2pt, topsep=3pt]

    \item Judge only against \textbf{this} policy: ignore whether
    other, unrelated conditions in a scenario might be invalid
    (that is captured separately).

    \item When unsure whether the Cedar policy \emph{can}
    express something, check the schema.

    \item There is no need to rush; accuracy matters more than speed.

\end{itemize}

\end{tcolorbox}

\end{document}